\pdfoutput=1
\documentclass[pdflatex,sn-nature]{sn-jnl}

\usepackage{graphicx}%
\usepackage{amsmath,amssymb,amsfonts}%
\usepackage[title]{appendix}%
\usepackage{xcolor}%
\usepackage{booktabs}%
\usepackage{xurl}%

\theoremstyle{thmstylethree}%
\newtheorem{definition}{Definition}%
\newtheorem*{definitionunnum}{Definition}%

\newcounter{paperbox}
\renewcommand{\thepaperbox}{\arabic{paperbox}}

\begin{document}

\title[Directed open-endedness]{Directed open-endedness: a framework for inhabitable stories}

\author*[1,2]{\fnm{Borja} \sur{G. Leon}}%
\author[1]{\fnm{Johnny} \sur{Venables}}

\affil*[1]{\orgname{Iconic}, \orgaddress{\city{London}, \country{United Kingdom}}}

\affil[2]{\orgdiv{Department of Computing}, \orgname{Imperial College London}, \orgaddress{\city{London}, \country{United Kingdom}}}

\abstract{What would it take to live inside a story, free to be someone else, somewhere else, as if it were real? Every established storytelling medium rests on an understood contract with its audience, but none offers terms such as these. Authored media deliver narrative significance, yet audiences participate only as witnesses, with limited agency if any. Open-ended worlds grant real freedom, but their novelty emerges indifferently, and the experience of any particular inhabitant is likely to be mundane. Foundation models are bringing capabilities that, for the first time, lead towards experiences whose contract joins narrative significance with the participant's freedom. We call them inhabitable stories. This emerging medium can be captured by a formal framework we describe as directed open-endedness (DOE), in which a director continuously steers interesting events into a participant's experience in pursuit of a creator's direction, while keeping its steering indistinguishable from the world's own workings. Just as writing a film differs from writing a novel, inhabitable stories ask their creators for a new craft, authoring what a story commits to rather than how it unfolds.}


\maketitle
{\renewcommand{\thefootnote}{*}\footnotetext{Corresponding author. E-mail: borja@iconicgames.ai}}

\section{Introduction}\label{section:intro}
We are at the dawn of a new era for media and entertainment. However, similar to when previous forms of storytelling emerged \cite{munsterberg1916photoplay, epstein2023art}, the early public debate about artificial intelligence (AI) in entertainment has primarily focused on what it will replace. In 2025 a studio announced that talent agencies were looking to sign Tilly Norwood, an AI-generated character, as an actress to be cast in film and television like any other. The actors responded with outrage, some calling for a boycott \cite{variety2025norwood, nbc2025norwood, cbs2025norwood}. The same year, the Indie Game Awards withdrew the Game of the Year it had just given to \emph{Clair Obscur: Expedition 33}, once the studio confirmed that generative AI had been used in its production \cite{pcgamer2025clairobscur, pcgamesn2025clairobscur}. More recently, the publisher of the acclaimed \emph{Grand Theft Auto VI} promptly stated that the game was built without generative AI \cite{techradar2026taketwo}. While legitimate, this debate on AI disrupting existing media is the first phase of a bigger conversation. Similar to how film cameras brought cinema and computers enabled video games, AI, arguably the most disruptive technology to date, is bringing about a new storytelling medium.

\begin{figure*}[t]
  \centering
  \includegraphics[width=\linewidth]{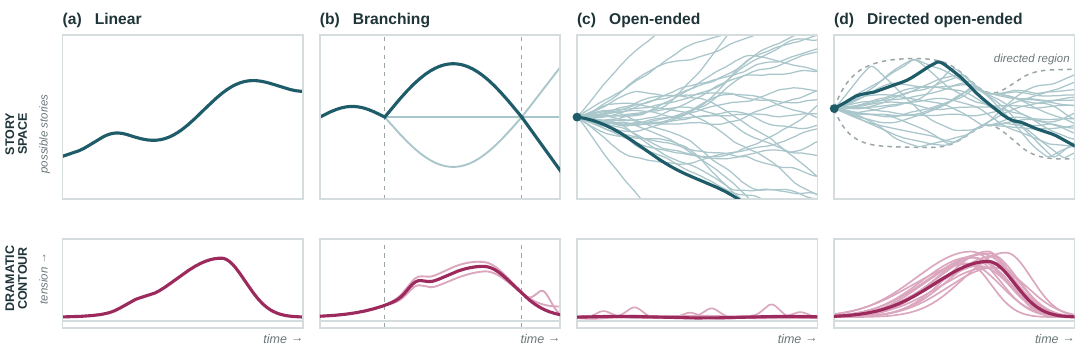}
  \caption{Schematic of four storytelling styles. The upper row shows story space: each light line is a possible story, a sequence of events the world admits, and the dark line is the story a participant actually lives. The lower row shows the dramatic contour of those stories, their tension over time. (a) Linear narrative presents a single story and shapes it throughout. (b) Branching narrative admits a few stories that split only at choice points fixed by its authors and typically fold back at choke points (dashed lines). (c) Open-ended narrative, also known as emergent narrative, admits an unbounded number of stories but shapes none of them, with tension staying low. (d) Directed open-ended narrative lets stories diverge at any moment, as in (c), but only within a directed region set by the creator's commitments (dashed lines): stories that reach its edge are steered back, so they keep the high narrative tension.}
  \label{fig:geometries}
\end{figure*}

In a similar fashion to Abbott \cite{abbott2008cambridge}, we call a story an event or a sequence of events, and a narrative the representation of a story.
For instance, the story of Romeo and Juliet had been narrated in various forms before Shakespeare staged it \cite{levenson2000romeo}, and it has since been given many other narratives, across mediums and centuries. Storytelling, different from a narrative, is more than a representation. Following the rhetorical approach to narrative \cite{phelan2017somebody}, we take storytelling to be the act of a teller presenting a story to an audience with a purpose. An illustrative example is the story of Mulan \cite{dong2011mulan}, who takes her father's place in the army. It has been retold for centuries since its first appearance in a Chinese folk ballad, and successive retellings have reshaped her to fit the values of their time and place. Even when the purpose is simply to delight the audience with a particular kind of story, we say that events chosen and arranged in this way carry narrative significance. Since its origins, storytelling has been carried by speech, images, writing, the stage, the printed book, film or the video game. The earliest forms include talking by firelight \cite{wiessner2014embers}, and paintings depicting stories that are at least 51,200 years old \cite{oktaviana2024narrative}. Stories often travel through several mediums. On the oral-formulaic account, the \emph{Odyssey} was recomposed by generations of oral poets before it was written down \cite{lord1960singer}, and has since been read, staged and filmed, most recently as the first feature film shot entirely on IMAX cameras \cite{nolan2026odyssey}.

Recent advances in AI have yielded foundation models that now sustain role-play in dialogue \cite{shanahan2023role, chen2024persona}, plan over increasingly long horizons \cite{park2023generative, paglieri2025balrog, balrog2026leaderboard, kwa2025measuring, carlini2026compiler, kenforthewin2026nethack}, and generate interactive environments \cite{bruce2024genie, valevski2025diffusion}, some of which can be explored and changed in real time \cite{deepmind2025genie3, deepmind2026genie4, decoder2026odyssey3, runway2026gwmworlds2, worldlabs2026frameboy}. Some world-model systems already plan a narrative timeline \cite{deepmind2026genie4} or let a user direct the scene around a player \cite{runway2026gwmworlds2}, and large language models can automate a director role for a cast of AI actors \cite{han2024ibsen, vezhnevets2025multiactor}. Together, these capabilities provide storytellers with characters that can improvise with their audience, directors able to steer the story at run time, and a world that adapts as the story unfolds. These advances are leading towards experiences whose contract joins narrative significance with freedom, and in which a story unfolds differently for each member of its audience \cite{anuttacon2025whispers, thewrap2025showrunner, koreaherald2025zeta, artificialagency2026gallium, iconic2025oversight}. We call them inhabitable stories.

Inhabitable stories are a new form of interactive storytelling, in which the audience's actions shape the story they experience \cite{riedl2013interactive}. An inhabitable story is one that unfolds around its audience while they live it. It starts with the creator committing to a direction: what the story is about, what purpose it serves, and the key narrative elements it
must include or avoid. Then, how that direction reaches the audience is decided during play by a director, which chooses and arranges events in response to the audience's actions and preferences. In the case of a single-person audience, i.e., the participant, they are free to act as they choose, with an agency that emulates the real world, while the events they meet still carry narrative significance (see Fig.~\ref{fig:geometries} for an illustration). For example,
consider a story in which the creator commits to a detective-like experience around the disappearance of someone the participant has recently met. The director then arranges occasions for the participant to meet people and, depending on whom they grow close to, chooses who disappears. Because AI improvises the delivery of the story during play, these experiences require authoring what a story commits to rather than how it unfolds. Thus, just as writing a film differs from writing a novel, creators of inhabitable stories need a new craft, which could be interpreted as a new form of art.

In this work, we characterise this emerging storytelling medium, introduce a formal framework that captures what it requires, and discuss how creators and audiences may need to engage with it. In particular, Section~\ref{section:media} provides an overview of how new mediums of storytelling have emerged in the past, and argues that common patterns in novel contracts with audiences and creative crafts are aligning again, this time around inhabitable stories. Then Section~\ref{section:oe} introduces open-endedness, the property that gives sandbox worlds their freedom, often at the expense of narrative significance. In Section~\ref{section:doe}, we define directed open-endedness (DOE), a mathematical framework for AI systems operating in this novel storytelling medium. Then, Section~\ref{section:inhabitable} discusses the contract that inhabitable stories offer their audiences and the new craft they ask of their creators. Finally, in Section~\ref{section:conclusions}, we discuss how the medium may evolve and which key areas AI still needs to improve, both as actors and as directors.

\section{New mediums, new crafts, new contracts}\label{section:media}
From oral tales to video games, storytelling has been carried by many mediums. Each medium suits some stories better than others, since its properties shape the narratives it can carry \cite{mcluhan1964understanding, ryan2004narrative}. For example, a painting can hold a story in a single scene or across a series \cite{soane_rakesprogress}, music can transmit one in a ballad or an opera, and novels can follow a private mind at length \cite{watt1957rise}. However, in this section we focus on the history and common patterns of the two mediums closest to inhabitable stories, namely cinema and video games.

New mediums do more than carry existing stories to new audiences. First, a novel medium asks its makers for a new craft, which may take years to mature. Taking cinema as an example, the earliest films focused on presenting views meant to astonish their audience more than stories \cite{gunning1986cinema}. It took film-makers about two decades to settle the editing conventions that let a story run across many shots, cutting between angles and places while keeping the action easy to follow \cite{bordwell1985classical}. Second, a new medium asks its audience to accept a new contract, i.e., an understood agreement about what the work offers and what it expects in return. A good example is the well-known anecdote of early film audiences fleeing from a train arriving on the screen \cite{loiperdinger2004lumiere}. Decades later, when radio was the new medium, some listeners took a radio drama of a Martian invasion, Orson Welles's \emph{The War of the Worlds}, for a news broadcast \cite{cantril1940invasion}. Both reactions grew in the retelling \cite{loiperdinger2004lumiere, schwartz2015broadcast}, yet their persistence suggests how strange a medium can seem before its contract with the audience is understood. Third, a new medium has to win over those who mastered the existing ones. Whether film could be art at all was long debated \cite{munsterberg1916photoplay, arnheim1957film}, as photography had been before it \cite{benjamin1969work}. Last, new mediums allow novel kinds of stories and purposes. For instance, the close-up in cinema let a story turn on a face, portraying feelings too subtle to be seen from a seat in a theatre \cite{balazs1970theory}.

Video games followed the same pattern. Early games, such as \emph{Pong}, offered game mechanics, much as early films had offered spectacle \cite{atari1972pong}. Their contract also changed the role of the audience, now called the player, who acts within the game, but only through the subset of actions and boundaries the game allows. In turn, games enabled a new kind of story, in which the audience is the protagonist and sees the results of their own choices. This is what Murray, writing about narrative in digital environments, calls agency \cite{murray1997hamlet}. The acceptance of video games was contested too, from a moral panic over violence in games in the 1970s \cite{kocurek2012agony} to the claim, as late as 2010, by a film critic that video games could never be art \cite{ebert2010games}. Despite such criticism, the Museum of Modern Art added video games to its collection in 2012 \cite{antonelli2022moma}.

Notably, making room for the participant's actions has created a tension that interactive storytelling has faced ever since. The more freedom the audience has, the harder a story is to shape, a problem known as the narrative paradox \cite{aylett1999narrative, louchart2003solving}.

Video games have mostly answered it in one of two ways. Branching narratives keep the story shaped by letting it split only at points fixed in advance by the author (Fig.~\ref{fig:geometries}b). In \emph{Detroit: Become Human}, for instance, a flowchart at the end of every scene shows the player the path they took among those prepared for them \cite{quanticdream2018detroit, zitani2018detroit}. The other way are open-world and sandbox games, such as \emph{Minecraft} \cite{mojang2011minecraft}, which give players a large world and let them decide what to do in it. Players describe these experiences as offering far more freedom \cite{hughes2021opening}, and perceived autonomy is associated with the enjoyment of games \cite{ryan2006motivational}. Stories may also emerge from play \cite{aylett1999narrative}, but they rarely carry narrative significance (Fig.~\ref{fig:geometries}c). For example, \emph{No Man's Sky} offered players a near-infinite, procedurally generated universe \cite{hellogames2016nomanssky}, yet critics found that its planets ``ultimately feel very uniform'' \cite{livingston2016nmsreview}. A year later, its developers added a storyline, which they described as giving the game ``a new context, quest system and branching narrative'' \cite{murray2017atlasrisesblog}. Research on interactive storytelling has long sought a middle way, with drama managers and AI directors that steer events while the audience plays \cite{riedl2013interactive, mateas2005structuring, booth2009ai}. However, those systems largely select and rearrange material written in advance.

In contrast, game masters and immersive theatre compose the story live, and can be seen as early forms of inhabitable stories. In tabletop role-playing games such as \emph{Dungeons \& Dragons} (D\&D), a game master composes the story around the players as they act \cite{fine1983shared, dnd5e}, while immersive theatre lets its audience walk through the story world among live actors \cite{machon2013immersive}. However, those systems do not scale, and by scale we mean two things. First, the audience: the ability to reach any number of participants at once, each living their own story whenever they choose. Second, the world: one that the audience sees and hears, and that can change as the story requires, rather than one described in words or built once as a stage set. This is why D\&D and immersive theatre stand to inhabitable stories in a similar fashion to how Hogarth's \emph{A Rake's Progress}, a series of eight paintings \cite{soane_rakesprogress}, stands to film. They show the experience before the means to deliver it fully exist. Inhabitable stories are the form of interactive storytelling that joins live composition with scale. To see how, we next introduce open-endedness, the property that gives sandbox games their freedom.

\section{Open-endedness}\label{section:oe}
Sandbox games leave their players free to decide what to do. In \emph{The Sims}, for instance, they guide the everyday lives of simulated people \cite{maxis2000sims}, and in \emph{Mount \& Blade II: Bannerlord} they explore, trade and conquer their way across a vast medieval world \cite{taleworlds2022bannerlord}. These games owe their freedom to a property known as open-endedness. The term entered the vocabulary of computing through artificial life, as a name for the property of biological evolution that proved hardest to reproduce in silico: its capacity to go on generating novelty and complexity indefinitely \cite{bedau2000open, mcshea2010biology, taylor2016open}. The concept has since travelled far from that origin. In 2016, AlphaGo, trained on human games and then on games against itself \cite{silver2016mastering}, defeated Lee Sedol, widely considered the strongest player of his decade, with moves that upended centuries of traditional wisdom \cite{deepmindalphago}. Automatic curriculum learning, including unsupervised environment design, generates new challenges for learning agents, which in turn adapt to tasks their designers never specified one by one \cite{wang2019poet, dennis2020emergent, adaptiveagent2023human}. More recently, foundation models have been used to write a continuing stream of new tasks, chosen to be both learnable and interesting \cite{faldor2025omniepic}. Open-endedness has also gained traction in AI research, including areas such as automated scientific discovery \cite{index2026inherent, lu2024aiscientist} and recursive self-improvement \cite{dina2026recursive, zhang2025dgm}. Stanley and Lehman went further, arguing that ambitious discoveries are often reached through stepping stones that no fixed objective would recognise \cite{stanley2015greatness, lehman2011abandoning}. For most of this history, however, the term was used more suggestively than precisely. A recent formulation due to Hughes and colleagues \cite{hughes2024openendedness}, and the one we adopt, addresses this:

\begin{definitionunnum}[Open-endedness]
From the perspective of an observer, a system is open-ended if and only if the sequence of artifacts it produces is both novel and learnable.
\end{definitionunnum}

Intuitively, novelty without learnability is noise, and learnability without novelty is a system the observer will eventually master, and exhaust. Abstract as these conditions are, a world that satisfies them from the perspective of its inhabitant offers an organic experience, akin to life in the real world.
That is, its events are new to the inhabitant, who can make sense of them but cannot foresee them.
 Much of contemporary game design labours to approximate such an experience, from the daily routines that animate the inhabitants of \emph{Red Dead Redemption 2} \cite{rockstar2018rdr2} to the living cities of the \emph{Grand Theft Auto} series \cite{rockstar2013gta5}. These experiences are anchored in the observer's perspective, which is why the role the observer plays in the formulation of open-endedness deserves a closer look. Nothing in the definition is intrinsic to the system, since novelty and learnability are judged against the observer's model.

This relativity has two consequences for storytelling. First, since open-endedness is a property of how a process appears from a perspective, not a disposition of the process towards it, an open-ended world promises novelty, not narrative significance. Interesting episodes arise in it only by chance, and the life of any particular inhabitant is likely to be mundane (Fig.~\ref{fig:geometries}c). Second, if open-endedness is a verdict rendered from a point of view, a world need only sustain that verdict from the perspective that matters, and for an inhabited world built for an audience, that perspective is the participant's. What the world looks like from anywhere else, the definition leaves unconstrained. How this opening may be exploited to deliver narrative significance is the question we take up in Section~\ref{section:doe}.

\section{Directed open-endedness}\label{section:doe}
Since a world needs only to sustain open-endedness from its participant's perspective, a director acting beyond that perspective can steer into it events that serve the creator's direction (Fig.~\ref{fig:geometries}d),
provided the participant can learn from those events but not fully predict them.
With that insight we define DOE as a formulation for an emergent form of storytelling that aims to raise, at once, the ceiling on the three intrinsic desirabilities that Murray identified in digital stories: immersion, agency and transformation \cite{murray1997hamlet}.

To guide the reader, we use a running example from cinema.
In the movie \emph{The Truman Show} \cite{weir1998truman}, Truman inhabits Seahaven, a town-sized stage they believe to be the regular world, while a showrunner orchestrates their life for an external audience and makes every event look like part of the world’s natural workings. A DOE world (DOEW) is similar to Seahaven, with one crucial distinction. Its ``showrunner'' optimises the experience of ``Truman'', not that of an audience.
Notably, the film also suggests why the steering itself should stay out of sight. Early on, a studio light labelled as the star Sirius falls from a clear sky and crashes beside Truman. Slips like this lead Truman to doubt Seahaven and, in time, to try to escape it. An inhabitable story runs a similar risk. It aims to unfold as organically as life in the real world (Section~\ref{section:oe}), and an event that the participant can tell was placed for them may break their willingness to take the world as real. Coleridge called this the willing suspension of disbelief \cite{coleridge1817biographia}, and Murray describes it instead as the active creation of belief \cite{murray1997hamlet}.
With these premises in place, we proceed to define directed open-endedness:

\begin{definition}[Directed open-endedness (DOE)]\label{def:doe}
Given a direction set by its creator, a directed open-ended system continuously steers new and interesting things into the experience stream of a partial observer embedded within it, in pursuit of that direction, such that the observer can understand and learn from them, but never fully predict or master them, nor distinguish the steered from the spontaneous beyond a given tolerance.
\end{definition}

Understanding and learning without full prediction or mastery follow from open-endedness as introduced in Section~\ref{section:oe}. However, DOE departs from open-endedness in three ways. First, the observer is an embedded participant rather than an external judge of the system’s outputs. It can only observe a portion of the system at a time, and its own actions shape the stream it judges. Second, of all the new and interesting things the observer could see, the director steers into its experience those that are interesting while serving the creator’s direction.
Third, which events were steered must stay hidden, within a tolerance the creator sets, for the reason the running example illustrates. Open-endedness alone does not require this, since players at a game master’s table know their story is steered and still cannot predict it. Such a table, however, is openly a game, with rules, dice and a visible game master. An inhabitable story aims for the feel of life, which leaves less room for noticed steering. Drama-management research has already listed invisibility as an important goal of its own \cite{roberts2008survey}. Intuitively, without hiding what is steered, the participant would feel railroaded, as if on paths
laid down in advance.

Box~\ref{box:doew} formalises a DOEW, whose skeleton resembles a partially observable Markov decision process (POMDP) \cite{kaelbling1998planning}. In our running example, the state $s$ is everything within Seahaven, including what Truman has perceived and remembers so far; Truman acts through $A_O$ and perceives through $\Omega$ only a slice of the world, e.g. the street they are in. The showrunner is the director, whose actions $A_D$ enter the transitions alongside Truman’s. Through $\Omega_D$, the showrunner perceives far more than Truman, e.g. every street through hidden cameras, but not what Truman thinks. The experiential utility $U$ scores how interesting Truman finds each new observation given what they have seen so far and, as Definition~\ref{def:doe} requires, rewards novelty and learnability in the sense of Section~\ref{section:oe}. The direction $\Delta$ is the set of states that realise the creator’s brief, e.g. that a detective story should unfold around Truman, or all of $S$ when the creator sets no direction; $\varphi_\Delta$ measures how close the world is to it, and $R_\Delta$ credits the director for the \emph{expected} proximity its action brings about. The direction weight $\kappa$, set by the creator, states how much that proximity counts against what Truman finds interesting, e.g. a high $\kappa$ keeps the detective story moving even when Truman would rather stay at home. Noticeability $\nu$ measures how much each new observation raises Truman’s awareness that the events they perceive were steered rather than spontaneous. Note that $\nu$ concerns particular events, not the existence of a director, which a participant may well know about (Section~\ref{section:inhabitable}). For example, a storm might be surprising but no likelier under a directing hand, so it can be novel without being noticeable, whereas rain that follows one person in an ordinary town is both. Because what Truman has seen accumulates, so does their awareness. A life too consistently interesting or thematic can betray a directing hand even when no single event does.

\bigskip
\noindent\fbox{\parbox{0.96\textwidth}{
\refstepcounter{paperbox}\label{box:doew}%
\textbf{Box \thepaperbox\ $|$ The directed open-ended world (DOEW).}\\[2pt]
A directed open-ended world is a tuple $W = \langle S, \mathcal{O}, \mathcal{O}_D, A_O, A_D, T, \Omega, \Omega_D, U, \Delta, \varphi_\Delta, \kappa, \nu, \varepsilon, \gamma \rangle$, where:
\begin{itemize}\setlength{\itemsep}{1pt}
\item $S$ --- the world state space, including the embedded observer's internal state (what it has perceived and remembers so far).
\item $\mathcal{O}$, $\Omega(o \mid s)$ --- the observations that can reach the observer, and their distribution given a state.
\item $\mathcal{O}_D$, $\Omega_D(o_D \mid s)$ --- the observations that can reach the director, and their distribution given a state.
\item $A_O$, $A_D$ --- the action sets of the observer and of the director.
\item $T(s' \mid s, a_O, a_D)$ --- the stochastic transition function.
\item $U(s_t, o_{t+1})$ --- the experiential utility of a new observation, given what the observer has perceived.
\item $\Delta \subseteq S$, $\Delta \neq \emptyset$ --- the direction: the states (which may record the world’s history) that realise the creator’s brief; $\Delta = S$ when there is no direction.
\item $\varphi_\Delta(s) \in [0, 1]$ --- the progress function: how close $s$ is to $\Delta$, equal to $1$ on $\Delta$.
\item $\kappa \in [0, \infty)$ --- the direction weight: how much the director favours the creator's direction over what interests this particular observer; $\kappa = 0$ makes the director ignore the direction.
\item $\nu(s_t, o_{t+1}) \in \mathbb{R}$ --- noticeability: how much a new observation raises the observer's awareness that the events it perceives were steered.
\item $\varepsilon \in [0, \infty)$, $\gamma \in [0, 1)$ --- the noticeability tolerance and the discount factor.
\end{itemize}
From $\varphi_\Delta$ and $T$ we derive the direction reward $R_\Delta(s_t, a_{D,t}) = \mathbb{E}\left[\varphi_\Delta(s_{t+1}) \mid s_t, a_{D,t}\right]$, the expected proximity to $\Delta$ of taking $a_{D,t}$ in $s_t$, over the world’s dynamics and the observer’s response.
}}
\bigskip

Given a DOE world $W$, the observer acts through its own policy $\pi_O$, based only on what it has perceived, and the director through a policy $\pi_D(a_{D,t} \mid h_{D,t})$, based on its own history $h_{D,t} = (o_{D,0}, a_{D,0}, \ldots, o_{D,t})$ of observations and actions. Its goal is to find a $\pi_D$ that:
$$\begin{gathered}\max_{\pi_D} \; \mathbb{E}_{\pi_D, \pi_O}\!\left[\textstyle\sum_t \gamma^t \left( U(s_t, o_{t+1}) + \kappa\, R_\Delta(s_t, a_{D,t}) \right)\right] \\ \text{subject to} \quad \mathbb{E}_{\pi_D, \pi_O}\!\left[\textstyle\sum_t \gamma^t\, \nu(s_t, o_{t+1})\right] \le \varepsilon.\end{gathered}$$
\noindent where $\kappa$ is the direction weight (Box~\ref{box:doew}); with $\Delta = S$ (so that $R_\Delta$ is constant) or $\kappa = 0$, the director serves the observer's experience alone. Perceiving only through $\Omega_D$, the director faces, given $\pi_O$, a constrained POMDP, which reduces to a constrained MDP \cite{altman1999constrained} when $\Omega_D$ reveals the full state. Because $\Omega_D$ still hides the observer's internal state, the director must infer that state, along with $\pi_O$ and $U$, from the observer's behaviour, as drama managers do through player modelling \cite{sharma2010drama}. Noticeability is signed, since some observations make steering less plausible. If $\nu$ is read as the rise in the observer’s log-odds that a given event was steered rather than spontaneous, the constraint bounds how far, on discounted average, its suspicion may sit above its prior, and $\gamma$ sets how far ahead the illusion is protected. We name this constraint the \emph{\textbf{Truman Condition}}, which is made possible by the asymmetry between the director’s perception, through $\Omega_D$, and the observer’s, through $\Omega$. Note that we bound noticeability with a constraint, instead of adding it to the objective next to $U$. This is because noticing one steered event can change how the participant reads the others. For example, a dull day makes Truman’s life less interesting only for that day. However, once Truman notices that one event was staged, they may start to doubt the rest as well.

The idea of a director that optimises the participant’s story is not new. In interactive storytelling research, a drama manager is a program that follows the player’s progress and intervenes in the game to keep the story on course \cite{mateas2005structuring, riedl2013interactive}. Since Bates proposed treating this task as a search over possible stories \cite{bates1992virtual, weyhrauch1997guiding}, drama managers have scored how likely the player was to notice each intervention \cite{nelson2005search, nelson2006reinforcement}, experience management has been framed as changing the dynamics of a game \cite{thue2012procedural}, and directors and experience managers have decided, or even rewritten, parts of the world the player has not observed \cite{booth2009ai, robertson2014finding}. DOE builds on all of these angles, yet, to our knowledge, no single prior formulation supports inhabitable stories on its own. DOE is a general framework for them that combines three elements: a director’s task grounded in a formal definition of open-endedness \cite{hughes2024openendedness}; noticeability as the participant’s
own accumulated awareness of which events were steered, bounded by the Truman Condition; and a cast to which the director can pass the price of that budget.

An interesting reflection is that the participant of a well-directed world is not fooled about inhabiting an open-ended world; they inhabit one. This is in the same vein as what Slater, in the study of virtual reality, calls the plausibility illusion, the sensation that what is happening is really happening \cite{slater2009place}. Formally, a system that is directed open-ended in the sense of Definition~\ref{def:doe} is open-ended from the participant's perspective under the definition of Hughes et al. \cite{hughes2024openendedness},
for as long as its director keeps what it steers novel, unpredictable and learnable to them, whatever the tolerance $\varepsilon$. In practice, a tight tolerance helps, since a participant who can single out the steered events could more easily learn the direction behind them.
 However, any direction other than $\Delta = S$ gives the director a fixed objective, of the kind that Stanley and Lehman warn against in what is considered the foundational book on open-endedness \cite{stanley2015greatness, lehman2011abandoning}; under their further requirement that open-ended discovery proceed without fixed goals, only such a system without a direction is open-ended. Setting a direction is therefore a trade the creator makes, giving up part of that freedom from goals in exchange for a story.

\subsection{Dec-DOEW}
A lone director acting on the environment is, however, a narrow picture of the worlds people care about. Most stories are driven by other people. Interactive drama has long paired a drama manager that sequences story beats with character agents that perform them \cite{mateas2005structuring}, and recent systems built on language models likewise separate a director or game master from the agents that play the characters \cite{han2024ibsen, vezhnevets2025multiactor}. Box~\ref{box:decdoew} extends our formalism to such a cast, which, given the director’s policy (with its history $h_{D,t}$ added to the state), shares a single reward and forms a decentralised POMDP \cite{bernstein2002complexity, oliehoek2016concise}.

\bigskip
\noindent\fbox{\parbox{0.96\textwidth}{
\refstepcounter{paperbox}\label{box:decdoew}%
\textbf{Box \thepaperbox\ $|$ The decentralised DOEW (Dec-DOEW).}\\[2pt]
A decentralised directed open-ended world extends a DOEW $W$ (Box~\ref{box:doew}) with a cast $C = \langle N, \{A_i\}, \{\mathcal{O}_i\}, \{\Omega_i\}, \{G_i\}, \{R_i\}, \{B_i\}, \mu \rangle$, so that a Dec-DOEW is the pair $\langle W, C \rangle$. In it, the director’s action set becomes $A_D = A_D^{\mathrm{env}} \times G_1 \times \cdots \times G_n$, the transition function becomes $T(s' \mid s, a_O, a_D^{\mathrm{env}}, a_1, \ldots, a_n)$, and:
\begin{itemize}\setlength{\itemsep}{1pt}
\item $N = \{1, \ldots, n\}$ --- the set of agents that are neither the director nor the observer, which we refer to as the cast.
\item $A_i$, $\mathcal{O}_i$ --- the action and observation sets of each cast member $i \in N$.
\item $\Omega_i(o_i \mid s)$ --- the observation function through which cast member $i$ perceives the state; the observer’s $\Omega$ and the director’s $\Omega_D$ are as in Box~\ref{box:doew}.
\item $G_i$ --- the \emph{cues}: the private goals $g_i \in G_i$ that the director can issue to cast member $i$, alongside its direct environment actions $A_D^{\mathrm{env}}$.
\item $R_i(s_t, g_{i,t}, s_{t+1})$ --- the cue-progress reward: how much a transition advances cast member $i$’s current cue.
\item $B_i(s_t, a_{i,t}, s_{t+1})$ --- the believability function: how consistent a behaviour is with cast member $i$’s character and situation, whether or not the observer sees it.
\item $\mu \in [0, \infty)$ --- the character weight: how much staying in character is worth relative to executing a cue. The direction weight $\kappa$ and the tolerance $\varepsilon$ are inherited from $W$.
\end{itemize}
}}
\bigskip

In a Dec-DOEW, the director’s constrained objective is unchanged, but besides acting on the environment through $A_D^{\mathrm{env}}$ it now issues private cues $g_i$ to the cast, and actors improvise their execution from what they locally observe. Intuitively, the director decides which way things should go, and the cast finds an in-world way to make it happen. Noticeability now also depends on the cast. For example, a bad actor who, in Truman’s sight, abandons her child to stop them from entering a street breaks character ($B_i$) and could consume the entire budget.

Formally, each cast member $i \in N$ acts through its own policy $\pi_i(a_i \mid o_i, g_i)$, with $o_i \sim \Omega_i(\cdot \mid s)$. Together, the cast pursues the director’s cues while each member stays in character,
and does both without revealing which events were cued.
We write this with a single reward that the whole cast shares,

$$\max_{\pi_1, \ldots, \pi_n} \; \mathbb{E}\!\left[\textstyle\sum_t \gamma^t \left( \sum_{i \in N} \left[ R_i(s_t, g_{i,t}, s_{t+1}) + \mu\, B_i(s_t, a_{i,t}, s_{t+1}) \right] - \lambda\, \nu(s_t, o_{t+1}) \right)\right],$$

where $\mu$ is the character weight (Box~\ref{box:decdoew}), and $\lambda$ acts as a price on noticeability: relaxing the director’s constraint with a Lagrange multiplier suggests such a price \cite{altman1999constrained}, which the director can pass on to its cast. Because the reward is shared, the cast pays that price on all the noticeability to which it contributes, economising on the creator’s budget without having to divide it among its members.

\begin{figure*}[t]
  \centering
  \includegraphics[width=\linewidth]{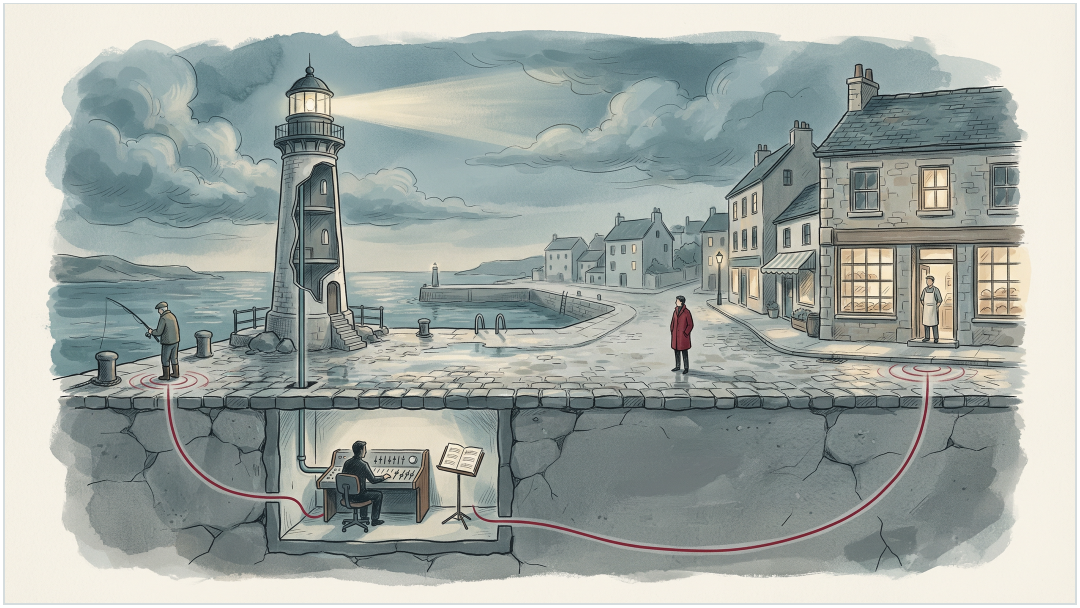}
  \caption{Indirect live direction in a decentralised directed open-ended world (Dec-DOEW). Above ground, the participant (burgundy) moves freely through Seahaven while cast members keep their regular lives through their believability $B_i$. Below ground, the director consults the creator's brief (the direction $\Delta$, pictured as a lead sheet in Section~\ref{section:inhabitable}) and steers the world through two channels, namely direct environment actions $A_D^{\mathrm{env}}$ (e.g. bringing a storm over the harbour) and private cues $g_i$ issued to individual cast members. Unbroken solid stone directly beneath the participant illustrates the Truman Condition ($\varepsilon$), which keeps steering out of sight so that events appear spontaneous from the participant's perspective. Each formal element is defined in Boxes~\ref{box:doew} and~\ref{box:decdoew}.}
  \label{fig:decdoew}
\end{figure*}

Returning to our running example, suppose that the direction $\Delta$ of Seahaven is a detective thriller revolving around the disappearance of someone Truman recently met. A script would fix the missing person and their relationship with Truman, and a plot-graph drama manager would typically choose among relationships written in advance. A Dec-DOEW director instead cues the cast to broaden Truman’s network in ways that look natural to them, e.g. an office offsite or a neighbour’s welcome party, and selects who disappears from the bonds that actually form. If none form, it keeps arranging new occasions, each more imaginative than the last. For example, a storm (through $A_D^{\mathrm{env}}$) hits Seahaven and, as Truman is about to get home, they see one person trapped by debris and another, unable to free that person alone, asking for help. Throughout, the cast keep their regular ``lives'' through $B_i$ and $\nu$ low, so that the illusion holds (Fig.~\ref{fig:decdoew}).

\section{Inhabitable stories}\label{section:inhabitable}

With the framework in place, we return to the medium itself. In Section~\ref{section:intro} we saw that inhabitable stories are emerging now because foundation models provide characters that improvise with their audience, directors that steer a story at run time and worlds that adapt as it unfolds. In this section, we discuss why audiences may want such stories, how creators could work with them, where they may meet friction with the habits of film and games, and the ethics of the contract they offer their audiences.

Section~\ref{section:doe} stated that DOE aims to raise the ceiling on the three desirabilities for audiences that Murray identified in digital stories \cite{murray1997hamlet}. To show this, we compare the detective thriller above with the earlier forms of Fig.~\ref{fig:geometries}. Agency is the power to take meaningful action and see its consequences unfold in the world. Unlike scripted or branching thrillers, and unlike a sandbox where no thriller may unfold at all, DOE lets Truman's own choices of whom to meet decide who disappears. Transformation is the medium's capacity to let its participant become someone else. Scripted and branching forms offer only the roles their authors wrote. In the Seahaven storm above, by contrast, Truman may become a rescuer, a role no script assigned them, and whatever bond forms there may decide who disappears. The third desirability, immersion, is the sense of being enclosed within a simulated reality and accepting it as one's surroundings. A branching story shows its edges when the prepared choices run out, and a sandbox may lose its hold once its events feel uniform (Section~\ref{section:media}). In DOE, keeping the cast believable ($B_i$) and the steering out of sight (Fig.~\ref{fig:decdoew}) leaves Seahaven enclosing, a story whose edges may never come into view.

\begin{figure*}[t]
  \centering
  \includegraphics[width=\linewidth]{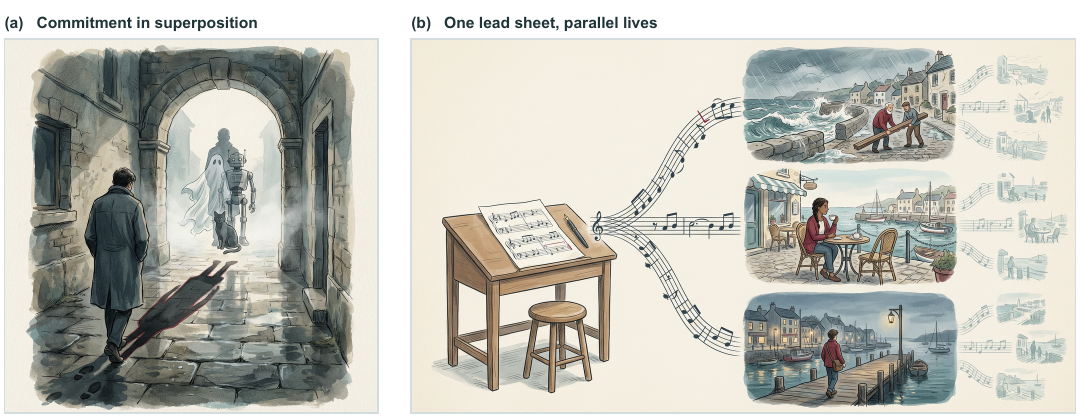}
  \caption{Authored commitments and creative scale in an inhabitable story. (a) A commitment held in superposition. The creator commits to a nemesis within the direction $\Delta$, while leaving open who or what fills the role, e.g. a rival, a ghost, a robot or a cat. Until the participant observes the nemesis, the director may steer towards whichever candidate the participant's own choices make fitting, casting one threat from several latent forms. (b) Creation ahead of play at scale. The creator writes a single lead sheet holding the commitments, non-goals and themes that define $\Delta$, the characters ($B_i$) and the rules of the world, then steps away from the desk. From that one sheet, separate directors compose parallel Seahaven stories simultaneously for different participants.}
  \label{fig:inhabitable}
\end{figure*}

Inhabitable stories also change what an authored commitment means. For example, a creator may commit to the story having a nemesis, while leaving open who or what that nemesis turns out to be, such as a rival, a ghost, a robot or even a cat. To borrow a metaphor from physics, the nemesis is in superposition until the story needs it (Fig.~\ref{fig:inhabitable}a). In the terms of Section~\ref{section:doe}, the states in the direction $\Delta$ differ in who the nemesis is, and the director may steer towards any of them as long as the participant has not yet observed who it is \cite{robertson2014finding}. Hence, the role can go to whoever the participant's own choices make fitting, much as the director of Seahaven selects who disappears. Unlike in a branching narrative, these are not alternatives written in advance (Fig.~\ref{fig:geometries}b).

For creators, this calls for a different way of working. The author of a novel decides every event, and the designer of a branching game decides every branch. The creator of an inhabitable story instead sets the terms within which the director composes. We picture these terms as a lead sheet, i.e. the page from which jazz musicians play a tune (Fig.~\ref{fig:inhabitable}b). It fixes the melody and chords, and leaves each performance to the players. First, the creator's lead sheet holds the commitments, such as the nemesis. It also holds the non-goals, i.e. events the story must never stage, and the themes the story returns to, e.g. trust and loss in the thriller. Together, these define the first element, the direction $\Delta$. Second, the sheet holds the characters.
They need deeper construction than a script asks for, since each cast member must stay believable, through $B_i$, in situations nobody wrote. Third, the sheet holds the rules of the world, rooted in the real world or in any creative alternative, e.g. a magical one. A world builds immersion by showing such rules and keeping them, so a single rule broken in the participant's sight, such as a glitch in its physics, can undo it. Note that these rules only bind what reaches the participant. Since the director acts beyond the participant's perspective (Section~\ref{section:doe}), both it and the cast can break a rule, and often would, provided that neither the break nor its traces fall into the participant's experience stream. Game designers draw a similar line between changes made in the wings and changes made on stage \cite{hunicke2004ai}.

Control, in turn, belongs to the director, which we picture as an artist at a mixing desk. One channel carries its environment actions $A_D^{\mathrm{env}}$, e.g. the storm over Seahaven, and each other channel carries the cues $g_i$ to one member of the cast (Fig.~\ref{fig:decdoew}). The director brings channels up and down live as the participant acts, and the cast improvise their cued parts in character. Note that the creator does not sit at the desk, since many participants, possibly millions, may play at once, each in their own world (Fig.~\ref{fig:inhabitable}b). Hence, the creator works ahead of play, and may revise the lead sheet from what many sessions reveal, much as studios update games after release.

The improvised authorship we just described entails that, as when previous mediums emerged, storytellers trained in other forms may need to reshape some habits. Nevertheless, part of the older craft carries over. For example, Aristotle observed that tragedy moves its audience most when events come by surprise and yet follow as cause and effect, and he warned against resolving a plot through a \emph{deus ex machina} \cite{aristotle1898poetics}. A director faces both demands, since Definition~\ref{def:doe} asks for events that the participant can learn from but not fully predict, and for steering that stays hidden. However, other devices become costly. A game designer can bring a player back on course with a cutscene or an invisible wall. In an inhabitable story, each such device spends part of the tolerance $\varepsilon$, so the director must find a cause within the world instead. Testing changes too, since a studio can in principle play through every branch of a game before release, whereas nobody can play through every story a director may compose. Evaluating such stories therefore remains an open problem (Section~\ref{section:conclusions}).

Going back to creation, a writer's main deliverable becomes a lead sheet in place of scenes in order. Game writers already work partly in this way, writing characters and systems alongside a plot. Hence, we expect this craft to grow from theirs, and to take years to mature, as the craft of film did (Section~\ref{section:media}). However,
writers and designers might hold that a story's meaning rests on the choices its author makes. On that view, handing the arrangement of events to a director may look like giving up authorship. We see it instead as moving authorship to a different level, much as Murray's procedural authorship has the author write the rules by which events appear, as well as the events themselves \cite{murray1997hamlet}. Whether audiences and critics will grant such work the standing of authored art remains open. However, film and video games met the same doubt (Section~\ref{section:media}), and we anticipate that, as with those art forms, inhabitable stories may in time gain their own recognition.

We also anticipate that ethics will be an important part of the contract that inhabitable stories offer their audiences. Steering a participant's experience without their noticing raises the question of where direction ends and manipulation begins. Susser and colleagues define manipulation as hidden influence, i.e. covertly influencing a person's decision-making by targeting and exploiting their decision-making vulnerabilities \cite{susser2019technology}. A director's influence is covert by design, since it hides which events it steered, within the tolerance $\varepsilon$. We argue that two safeguards may keep such direction apart from manipulation, namely the participant's consent and the director's restraint. First, and unlike Truman in the film, participants should know that the world is directed, as tabletop players know that a game master sits at the table, while not knowing which events were steered. Such knowledge need not spoil the experience. Players who were told how a game adapted to them reported more immersion, whether or not it actually adapted \cite{denisova2019player}. Suspicion about particular events seems to matter more. In a study of online profiles, those suspected of being written by AI were trusted less only when they were mixed with profiles believed to be written by people \cite{jakesch2019ai}. An inhabitable story is a similar mix of steered and spontaneous events. Second, the director should serve the experience the participant chose, and not exploit what it learns about them. For example, the detective thriller of Section~\ref{section:doe} chooses who disappears from the bonds Truman forms. A director should not use such attachments to keep a participant engaged against their own interest. Since the objective of Section~\ref{section:doe} has no term for the participant's wellbeing, limits that protect it, such as content the participant has ruled out or a cap on session length, could enter as further constraints next to the Truman Condition.

\section{Future and conclusions}\label{section:conclusions}
Inhabitable stories are in their earliest days. Much as cinema and video games took years to find their conventions (Section~\ref{section:media}), both the medium and the AI systems it relies on still face clear limitations. As directors, models face a constrained POMDP solved online and, different from actors in movies or games, cannot rehearse on real participants (Boxes~\ref{box:doew} and~\ref{box:decdoew}). Yet, foundation models still struggle to plan coherently over long horizons, including in interactive games \cite{kwa2025measuring, paglieri2025balrog, balrog2026leaderboard}. As actors, language models can sustain a persona in dialogue \cite{shanahan2023role, chen2024persona}, and recent systems already pair a director with cast agents \cite{han2024ibsen, vezhnevets2025multiactor}. However, executing private cues $g_i$ within character ($B_i$) without revealing which events were steered remains largely untested over extended play. Both the AI models themselves and how human actors tune them to behave as they would in unscripted situations remain to be proven. Meanwhile, generative world models are advancing quickly \cite{deepmind2026genie4, runway2026gwmworlds2, worldlabs2026frameboy}, yet keeping worlds persistent and rule-consistent across long play is still difficult.

Our DOE and Dec-DOEW formulation also leaves multiple uncertainties unanswered. Box~\ref{box:doew} takes the experiential utility $U$, noticeability $\nu$ and progress function $\varphi_\Delta$ as given. In practice, however, $\varphi_\Delta$ is hard to specify, and a director perceiving only through $\Omega_D$ never observes $U$ or $\nu$ directly. Player modelling \cite{sharma2010drama} and foundation-model judges of interestingness \cite{faldor2025omniepic} offer routes to estimating $U$, whereas $\nu$ lacks an agreed proxy. Hence, a director enforces the Truman Condition only under its own model of the participant. A misspecified model may therefore breach the tolerance $\varepsilon$ without the director noticing. Another limitation is that we assume a single embedded observer. Extending DOE to shared worlds, where events overlap and participants may compare stories afterwards, remains future work. Note that non-goals sit inside $\Delta$ and are weighted softly through $\kappa$. Strict exclusions could instead enter as further constraints alongside the Truman Condition \cite{altman1999constrained}.

Several empirical and practical questions are left open for future work. How should creators evaluate stories when nobody can play through every trajectory a director may compose (Section~\ref{section:inhabitable})? Quality-diversity algorithms such as MAP-Elites \cite{cully2015robots, mouret2015illuminating}, which systematically map diverse, high-performing behaviours across a search space, offer one potential route to probing the range of stories a director can produce and surfacing failure cases before release. Measuring noticeability across long sessions also requires methods beyond single-scene experiments on the plausibility illusion in virtual reality \cite{slater2009place}, and auditing $\varepsilon$ in practice depends on such measures. Empirical evidence is also limited on how audiences respond once early novelty wears off, since our discussion draws on neighbouring media. Last, practical safeguards remain open. Whether practices from tabletop and live-action role-play \cite{bowman2025philosophies} carry over, and where unnoticed steering begins to influence audiences unduly \cite{moyerguse2008toward, susser2019technology}, must be studied alongside early systems.

How should these challenges be met? It is beyond the scope of this paper to prescribe solutions. Our aim here was to provide a conceptual and formal framework for thinking and talking about inhabitable stories as they emerge. However, the public conversation on AI in entertainment still focuses mostly on what it will replace (Section~\ref{section:intro}). By characterising inhabitable stories and formalising directed open-endedness, we hope to help researchers and storytellers examine this medium on its own terms and shape it together. Done well, such collaboration can empower creators to develop new skills and open users to new horizons of imagination and immersion that were previously out of reach.
\clearpage

\bibliography{references}

\end{document}